\documentclass{article}
\usepackage{microtype,graphicx,booktabs,hyperref}

\newif\ifRakingPreprint
\RakingPreprinttrue
\ifRakingPreprint
  \usepackage[preprint]{icml2027}
  \hypersetup{pdfsubject={Research preprint}}
\else
  \usepackage{icml2027}
\fi
\usepackage{xurl,amsmath,amssymb,mathtools,amsthm,pgfplots}
\pgfplotsset{compat=1.18}

\newtheorem{proposition}{Proposition}
\newcommand{\TV}{\operatorname{TV}}
\newcommand{\KL}{\operatorname{KL}}
\newcommand{\EE}{\mathbb{E}}
\newcommand{\ind}{\mathbf{1}}
\newcommand{\methods}{Dataset & Independent & Race & Copula & CTGAN & TabSyn & ARGN & Trees}
\icmltitlerunning{Reducing Count Error in Synthetic Tables}
\begin{document}
\twocolumn[
  \icmltitle{Reducing Count Error in Synthetic Tables with Raking and Coupled Sampling}
  \ifRakingPreprint
    \begin{icmlauthorlist}
  \icmlauthor{Hesam Fallahian}{ibhs}
\end{icmlauthorlist}
\icmlaffiliation{ibhs}{Insurance Institute for Business \& Home Safety, Richburg, SC, USA}

  \else
    \begin{icmlauthorlist}
      \icmlauthor{Anonymous Authors}{anon}
    \end{icmlauthorlist}
    \icmlaffiliation{anon}{Anonymous Institution}
    \icmlcorrespondingauthor{Anonymous Author}{anonymous@example.com}
  \fi
  \icmlkeywords{tabular synthesis, marginal queries, calibration, negative dependence}
  \vskip 0.3in
]
\printAffiliationsAndNotice{}

\begin{abstract}
How much model complexity is necessary to preserve low-order counts in a synthetic table? Tab Raking estimates frequency tables, recalibrates them on each partially generated batch and couples categorical draws by stratifying exponential races. For a fixed prefix, the race preserves each row's law and reduces subgroup counts in convex order relative to independent draws for any subset of outcome codes, with a computable variance reduction bound. Across six datasets, recalibration and coupling reduce mean held-out pairwise total variation from 0.06517 to 0.06016 for 5,000 rows, with coupling alone contributing 0.00156. Stratified inverse-CDF sampling scores slightly better on average (0.05997) but can double the variance of an individual cell. In a separate seven-dataset comparison, this simple statistical generator achieves lower mean pairwise error than saved CTGAN, TabSyn and TabularARGN releases, while predictive performance varies by task.
\end{abstract}

\section{Introduction}
Consider a release of 5,000 synthetic shopping sessions. If 120 sessions belong to returning visitors with a fitted purchase rate of 15\%, the target for this group is 18 purchases. Independent Bernoulli draws at that rate give a standard deviation of almost four purchases. Rounding the count to 18 looks attractive until a second analyst asks for purchases by month. The groups overlap, their target totals can disagree, and both analysts may ask about subsets that were never specified to the generator.

Two decisions determine the accuracy of such a release. First, what probabilities should the generator assign to the actual rows in hand? A model calibrated on the mix of contexts in the training data may miss its targets when the mix changes. Second, given these probabilities, how should it draw the outcomes together? Row-wise likelihood cannot distinguish sampling schemes with identical one-row laws. A count query can, because its error depends on covariances across rows.

We study both decisions in a sequential generator called Tab Raking. Each new column has a small set of earlier columns as parents. We translate fitted parent--child rates into counts using the current batch, then apply iterative proportional fitting to a matrix with one row per record. This avoids constructing a joint contingency table of the parents. We then stratify the random clock of each categorical outcome across nearby rows.

Our main result concerns the second decision and applies to any supplied matrix of row probabilities. For any specified group of rows and subset of codes, the race cannot increase expected convex loss on the count compared with independent draws. We characterize when the variance improvement is strict and give a lower bound computable before sampling. This distinguishes a reduction in sampling noise from a change in the probabilities themselves.

A paired factorial study separates recalibration from coupling. The gain from coupling is largest in small batches, where sampling noise matters most. We then ask a practical question. If the analyst needs accurate one- and two-column counts, how much model complexity does that workload require? We compare the statistical generator with saved outputs of three neural models and examine where the ranking changes as the workload moves from counts to prediction.

\ifRakingPreprint
  The Tab Raking implementation is available at \url{https://github.com/samfallahian/tab-raking}.

\fi

\section{Related Work}
\paragraph{Synthesis from margins.}
Iterative proportional fitting (IPF) and its information-projection interpretation are classical \citep{deming1940,csiszar1975}. Synthetic population construction uses marginal constraints \citep{beckman1996}. The package \texttt{synthpop} supports categorical IPF with selected margins and structural zeros \citep{nowok2016,synthpopipf}. DISCO constructs individual rows by combinatorial optimization of pairwise probabilities \citep{disco2026}. Private-PGM fits graphical models to marginal measurements, and RAP optimizes synthetic records against queries \citep{mckenna2019,aydore2021}. Our unit of optimization is a single new column across an already generated batch. We use neither a new IPF objective nor a privacy mechanism. Our fixed-calibration control tests what changes when the same fitted tables are reconciled on the generated contexts rather than on real contexts.

\paragraph{Dependent sampling.}
Latin hypercubes stratify random inputs \citep{lhs1979}. Earlier microdata synthesis combines them with rank-correlation matching \citep{dandekar2002}. Dependent rounding can preserve marginals and tightly control vertex degrees in bipartite graphs \citep{gandhi2006}. Here groups can overlap and need not be specified at sampling time.

The closest sampling construction is the antithetic Gumbel method in CARMS \citep[Algorithm 2]{carms2021}. It couples uniforms separately for each category to estimate gradients. Taking negative logarithms of the race times gives the same Gumbel-max representation \citep{maddison2016}. We use independent Latin hypercubes across outcomes, allow a different probability vector in each row, and analyze subgroup counts. The key is that one common orientation of the clocks makes each row's membership in a specified set monotone. This lets us apply classical negative association and convex comparison \citep{negative1983,shao2000}. We also compare to a Dirichlet coupling adapted from CARMS.

\paragraph{Tabular generators.}
CTGAN models conditional samples adversarially \citep{ctgan2019}, TabularARGN learns autoregressive distributions \citep{tiwald2025}, and TabSyn uses diffusion in a learned latent space \citep{tabsyn2024}. Other diffusion approaches include TabDDPM and TabDiff \citep{kotelnikov2023,tabdiff2025}. These models can learn interactions not represented by pairwise tables. Query-centric evaluation motivates testing the actual workload alongside predictive transfer and distinguishability \citep{tabquery2026}. We use saved outputs of CTGAN, TabularARGN and TabSyn as a secondary comparison. The main experiments refit all methods on the same splits.

\section{Calibrating a Generated Prefix}
\label{sec:method}
Let $n$ be the number of rows in the batch. Generate columns in order. At step $j$, the \emph{prefix} consists of the $n$ rows of columns $1,\ldots,j-1$. We encode column $j$ into $K$ outcomes. The fitted model contains a marginal $m$ and conditional tables $\theta_a(k\mid g)$ for a small set of previous columns $a$, called parents. We suppress $j$ where unambiguous.

\paragraph{Estimating the tables.}
The default order respects schema dependencies, places a discrete prediction target early or a continuous one late, and otherwise follows the schema. The automatic recipe selects up to six earlier columns by a bias-adjusted association score, including required parents first. With multiple parents, training counts $C_a$ give
\[
 \theta_a(k\mid g)=
 \frac{C_a(g,k)+3m(k)}{\sum_\ell C_a(g,\ell)+3}.
\]
An explicitly designated support parent can instead keep unsmoothed counts. Root columns and single-parent columns use stratified inverse-CDF sampling from the marginal or unsmoothed conditional within each parent level. These steps are identical in all four experimental conditions. Appendix~\ref{app:protocol} gives encoding and selection details.

\paragraph{From training frequencies to batch targets.}
Let $g_a(i)$ be the generated code of parent $a$ in row $i$, and let $n_a(g)$ be its multiplicity. Define the target $T_a$ and the expected counts $E_a$ for a row-stochastic matrix $q$:
\begin{align}
 T_a(g,k)&=n_a(g)\theta_a(k\mid g),\label{eq:target}\\
 E_a(g,k;q)&=\sum_{i:g_a(i)=g}q_{ik}.\label{eq:expected}
\end{align}
For instance, if 120 generated sessions are returning visitors and the fitted purchase rate in that group is 0.15, its purchase target is 18. Monthly rates impose a second set of counts on overlapping rows. We do not change the generated months or visitor types.

For permitted outcomes let $p_i^0$ be the normalized marginal restricted to row $i$'s support. When feasible, the ideal calibration problem is
\begin{equation}
 \min_{q_i\in\Delta_K}\;\sum_i\KL(q_i\|p_i^0)
 \quad\text{s.t.}\quad E_a(q)=T_a\quad\forall a .
 \label{eq:kl}
\end{equation}
Disallowed coordinates remain zero. The feasible minimizer is unique by strict convexity on the permitted support. At an interior solution, the Lagrange conditions give
\[
 q_{ik}\ \propto\ p_{ik}^0
 \exp\!\left(\sum_a \lambda_{a,g_a(i),k}\right).
\]
The factors depend on how the partitions intersect in this batch, even though each fitted table uses only one parent.

\paragraph{Finite implementation.}
Initialize each row from $m$ with forbidden entries zeroed. Reject an empty support. The first normalization follows the first scaling. For each parent in recipe order compute
\begin{align}
 r_a(g,k)&=\operatorname{clip}_{[0.05,20]}
 \frac{T_a(g,k)}{\max\{E_a(g,k;q),10^{-12}\}},\nonumber\\
 q_{ik}&\gets\frac{q_{ik}r_a(g_a(i),k)}
 {\sum_{\ell}q_{i\ell}r_a(g_a(i),\ell)}.\label{eq:update}
\end{align}
The implementation performs six sweeps. With exact ratios on positive entries, group scaling and row normalization are KL projections onto the respective constraints. We do not assume that the finite updates solve Equation~\eqref{eq:kl}. The evaluated automatic recipes use no explicit outcome masks.

\paragraph{Why a residual can remain.}
Let $e_a=\TV(E_a/n,T_a/n)$, where $\TV(P,Q)=\frac12\|P-Q\|_1$, and let $t_a(k)=\sum_g T_a(g,k)/n$. All $E_a/n$ share the same child marginal $\bar q$. Marginalization contracts TV, so
\begin{equation}
 e_a+e_b\ \geq\ \TV(t_a,\bar q)+\TV(\bar q,t_b)
 \ \geq\ \TV(t_a,t_b).
 \label{eq:floor}
\end{equation}
Thus even two perfectly estimated conditional tables can imply incompatible total numbers of purchases after the context mix changes. Even with matching totals, identical partitions can prescribe conflicting group rates. This is a calibration issue, separate from randomness in drawing outcomes.

\section{Coupling the Draws}
\label{sec:race}
Fix the prefix and the matrix $q$ after any calibration procedure. Independent categorical draws $Y_i$ yield counts $\widetilde T_a$. A sum of independent one-hot vectors has variance trace equal to the sum of its individual variance traces, so
\begin{align}
 \EE\|\widetilde T_a-T_a\|_F^2
 &=\|E_a-T_a\|_F^2 \nonumber\\
 &\quad+\sum_i(1-\|q_i\|_2^2).\label{eq:risk}
\end{align}
More calibration sweeps cannot remove the second term at fixed $q$. We instead change the dependence between draws.

\paragraph{Why not stratify a single uniform?}
Consider two rows with probabilities $(0,\frac12,\frac12)$ and $(\frac12,\frac12,0)$. Randomly allocate one uniform from each half of $[0,1]$ to the rows and apply their inverse CDFs. The middle category is selected twice or never. Its count has mean one and variance one, twice the independent variance. For a binary outcome a common threshold orientation suffices. Here the same category occupies opposite halves of the two CDFs. Outcome ordering should not determine which cell receives this penalty.

\paragraph{A stratified race.}
Sort the rows lexicographically by their parent codes in recipe order, then partition them into consecutive blocks of 32, allowing a shorter final block. For each block of size $b$, independently for each outcome $k$, choose a uniform permutation $\pi_k$ of $0,\ldots,b-1$. With fresh independent $V_{ik}\sim\mathrm{Unif}(0,1)$ set
\begin{equation}
 U_{ik}=\frac{\pi_k(i)+V_{ik}}{b},\qquad
 Y_i=\arg\min_{k:q_{ik}>0}\frac{-\log U_{ik}}{q_{ik}} .
 \label{eq:race}
\end{equation}
Here $i$ indexes rows within the block. Use independent random inputs across blocks and restore row order. Sorting places rows that share early parent levels near one another. The result below does not require sorting quality, identical rows, positive mass on every outcome, or an exact calibration solution.

\begin{algorithm}[t]
\caption{One batch of Tab Raking proposals}
\label{alg:synthesis}
\begin{algorithmic}[1]
\REQUIRE Fitted tables, ordered parent sets, batch size $n$
\STATE Initialize a prefix of $n$ empty rows
\FOR{each column $j$ in generation order}
  \IF{$j$ has at most one parent}
    \STATE Stratify draws within each available parent level, or over all rows for a root
  \ELSE
    \STATE Form $T_a$ from prefix counts by Eq.~\eqref{eq:target}
    \STATE Initialize $q$ with the masked marginal
    \FOR{six sweeps in parent order}
      \STATE Apply Eq.~\eqref{eq:update} for each parent
    \ENDFOR
    \STATE Sort row indices by the tuple of parent codes
    \FOR{each consecutive block of at most 32 indices}
      \STATE Draw codes by Eq.~\eqref{eq:race} into original positions
    \ENDFOR
  \ENDIF
  \STATE Store codes for later parents and decode column $j$
\ENDFOR
\STATE \textbf{return} decoded proposal rows
\end{algorithmic}
\end{algorithm}

\begin{proposition}[Conditional cell-count comparison]
\label{prop:race}
Fix the prefix, $q$, and blocks before sampling. The race has $\Pr(Y_i=k)=q_{ik}$ for each row. For any fixed subset $G$ of rows and any fixed set $S$ of outcome codes, write $N=\sum_{i\in G}\ind\{Y_i\in S\}$. Let $N^\perp$ be the same count under independent categorical draws from the same $q_i$. For every convex $\phi$,
\begin{equation}
             \EE\phi(N)\ \leq\ \EE\phi(N^\perp).
 \label{eq:convex}
\end{equation}
All expectations are conditional on these fixed inputs.
\end{proposition}

\begin{proof}
Within a row, the $U_{ik}$ are independent uniforms because permutations and jitters are independent across outcomes. The clocks therefore have independent exponential laws with rates $q_{ik}$ on positive coordinates. The probability of winning is the rate divided by the sum of rates, giving the claimed marginal law.

For a fixed $S$, orient each input as $W_{ik}=U_{ik}$ for $k\in S$ and $W_{ik}=1-U_{ik}$ otherwise. The indicator of a win by $S$ is nondecreasing in every oriented coordinate. Increasing one speeds up a member or slows down a competitor. This orientation is common to all rows, irrespective of their rates.

Recall that disjoint, nondecreasing functions of a negatively associated family have nonpositive covariance. A uniform permutation of fixed values is negatively associated. Independent unions and nondecreasing functions on disjoint coordinate sets preserve this property \citep{negative1983}. For each outcome, reflection simply reverses the stratum labels and reflects the independent jitters. Hence its oriented inputs are negatively associated. Taking the independent union over outcomes and blocks, then applying the row-wise indicators to disjoint inputs, gives negatively associated Bernoulli variables.

For completeness, let $X$ be one such indicator and $R$ the sum of the others. Convexity makes $\Delta\phi(r)=\phi(r+1)-\phi(r)$ nondecreasing. Thus
\begin{align*}
 \EE\phi(R+X)&=\EE\phi(R)+\EE[X\Delta\phi(R)]\\
 &\leq\EE\phi(R)+\EE X\,\EE\Delta\phi(R).
\end{align*}
The last expression replaces $X$ by an independent copy. Repeating for the remaining indicators proves Equation~\eqref{eq:convex}, the Bernoulli case of the comparison of \citet{shao2000}.
\end{proof}

\paragraph{Consequence for marginal queries.}
Take $\phi(x)=|x-t|$ or $(x-t)^2$ for a fixed target $t$. Summing over cells proves that expected TV and expected squared count error cannot increase for any fixed histogram of prefix groups crossed with a partition of the outcome codes. Linearity permits a nonnegative weighted sum over overlapping histograms. No joint negative association across \emph{different} cells is required. In particular, the result applies to an unselected earlier column as well as to each parent. It also applies to a fixed external target, not just the fitted counts.

The result compares expectations at a single fixed prefix. Later columns use the sampled codes, numeric evaluation bins can cut through fitted outcomes, and screening changes which rows survive. We therefore test end-to-end held-out TV separately.

\subsection{How much variance must the race remove?}
\label{sec:bound}
Convex order allows equality. For example, a count touching only one row per block has the independent law. We now show that the overlap of the rows' supports determines whether any improvement is possible for a given cell.

\begin{proposition}[Gain from a shared clock]
\label{prop:gain}
Let $X_i=\ind\{Y_i\in S\}$, $p_i=\sum_{k\in S}q_{ik}$ and consider distinct rows $i,j$ of a block of size $b$. For any outcome $k$ let
\[
 h_{ik}(r)=\EE[X_i\mid\pi_k(i)=r]-p_i,
 \quad 0\le r<b .
\]
Then for each $k$,
\begin{equation}
 -\operatorname{Cov}(X_i,X_j)\ \ge\
 \frac{\langle h_{ik},h_{jk}\rangle}{b(b-1)}\ \ge\ 0 .
 \label{eq:gain}
\end{equation}
The count variance is strictly smaller than under independence if and only if some two rows in $G$ in the same block have $0<p_i,p_j<1$ and share a positive-rate outcome.
\end{proposition}

\begin{proof}
Condition on the two labels for $k$. Their jitters remain independent and the other clocks retain their joint law. The argument of Proposition~\ref{prop:race} gives nonpositive conditional covariance. The two conditional means depend only on their respective labels. Since the labels are sampled without replacement and both vectors sum to zero, their covariance is $-\langle h_{ik},h_{jk}\rangle/[b(b-1)]$.

Both vectors are monotone in the same direction. To check strictness, take $k\in S$ with $a=q_{ik}\in(0,1)$. Given $U_{ik}=u$, the $k$ clock wins with probability $u^{(1-a)/a}$. Otherwise the winner among the other clocks belongs to $S$ with probability $(p_i-a)/(1-a)$, by independence of the winning index and minimum time. Thus
\[
 \EE[X_i\mid U_{ik}=u]=
 \frac{p_i-a+(1-p_i)u^{(1-a)/a}}{1-a}.
\]
For a nonconstant indicator this is strictly increasing. Taking the complement gives strict decrease for $k\notin S$. Averaging over successive strata preserves strictness. The inner product of centered equally ordered vectors is nonnegative, strictly positive when both are strictly ordered, by summing pairwise differences multiplied together. Zero rates and constant indicators give zero vectors. Finally, rows with disjoint supports or in different blocks use independent inputs. Summing covariances proves the criterion.
\end{proof}

\paragraph{Computing the bound.}
For a singleton $S=\{k\}$, integrating the power of $u$ yields
\begin{equation}
 h_{ik}(r)=a\left[b\left\{\left(\tfrac{r+1}{b}\right)^{1/a}
 -\left(\tfrac{r}{b}\right)^{1/a}\right\}-1\right]
 \label{eq:single}
\end{equation}
for $a>0$, and zero otherwise. For each histogram cell, sum Equation~\eqref{eq:gain} over ordered distinct row pairs in the same block and cell group, using the clock of that cell's outcome. This lower bounds the reduction in squared count risk because the mean is unchanged. One must not add bounds from multiple clocks for the \emph{same} cell. The calculation uses $\|\sum_i h_{ik}\|^2-\sum_i\|h_{ik}\|^2$ within each group and block, avoiding explicit row pairs.

\paragraph{An exact example.}
Consider a block of $b\geq 2$ rows, each with two equiprobable outcomes. For $s$ specified rows in the block, let $N_s$ count wins by the first outcome. Then
\begin{equation}
 \operatorname{Var}(N_s)=\frac{s}{4}
 -\frac{s(s-1)(2b-1)}{12b(b-1)}.
 \label{eq:block}
\end{equation}
Appendix~\ref{app:bound} gives the calculation. For a whole block the variance is $(b+1)/12$, versus $b/4$ independently. At $b=32$ it falls from 8 to 2.75. In contrast, a query touching only one row per block gains nothing because blocks are independent. This explains the benefit of putting rows from the same group in a common block. The example does not imply that this ordering is optimal for heterogeneous rows.

\paragraph{Computation.}
For $d$ parents, $K$ codes and $I$ passes, the dense row updates cost $O(IndK)$ plus work on parent tables, with sparse group summation. For bounded $d$, sorting adds $O(n\log n)$ and the races add $O(nK)$ work. The working matrices for the draws require $O(nK)$ space. Storing $d$ sparse group maps and targets adds $O(nd+K\sum_a L_a)$ for $L_a$ levels per parent. This avoids a joint histogram over all parent combinations but can still be expensive for a single very wide column.

\section{Experiments}
\label{sec:design}
\paragraph{Primary endpoint.}
For each column pair, compare the normalized two-way histogram of 5,000 synthetic rows to that of the real holdout by TV, then average over all pairs. We use training octiles for numeric columns and keep up to 12 leading discrete levels, with explicit missing and pooled levels. These bins differ from the generator's encoding. For a given pair, TV equals the largest absolute probability error over unions of its cells. The mean therefore has an interpretation in terms of two-column counting queries. It does not bound the worst pair. One- and three-way TV, association retention, hard-rule validity, detector AUC, predictive utility and runtime are secondary.

\paragraph{Factorial design.}
We use Adult, Bank Marketing, California Housing, Credit Card Fraud, MAGIC Gamma and Online Shoppers. On each of three additional random partitions (301--303) we run three generation seeds (17, 42, 123) in each of four conditions, for 216 proposal tables. We fix the learned tables, order, encodings, smoothing and pass budget within each split. \emph{Fixed} multiplies together the correction factors recorded during calibration on up to 5,000 real fitting prefixes and applies the frozen factors to each synthetic row, followed by normalization. \emph{Batch} recalculates them on each generated prefix. Both use either independent multi-parent draws or Equation~\eqref{eq:race}. We score proposals before screening so the comparison isolates the two decisions. A preceding exploratory study on different partitions is reported separately.

\begin{table*}[t]
\centering
\caption{Factorial comparison before screening. Each entry averages 54 proposal tables with equal weight per dataset. Soft TV compares expected counts with fitted targets. Sampled TV uses realized counts. Risk is squared count error per row. The adjacent column gives the independent-draw expectation on each method's own prefixes (Equation~\ref{eq:risk}). TV$_r$ is held-out order-$r$ error. Valid is the fraction passing hard rules.}
\label{tab:mechanism}
\small
\setlength{\tabcolsep}{4pt}
\begin{tabular}{llrrrrrrrr}
\toprule
Calibration & Draw & Soft TV & Sampled TV & Risk & Indep.\ risk & TV$_1$ & TV$_2$ & TV$_3$ & Valid\\
\midrule
Fixed & Independent & 0.03168 & 0.09968 & 0.89818 & 0.89768 & 0.02415 & 0.06517 & 0.14704 & 0.99923 \\
Fixed & Race & 0.03078 & 0.09329 & 0.74201 & 0.88633 & 0.02292 & 0.06361 & 0.14547 & 0.99907 \\
Batch & Independent & 0.00569 & 0.09202 & 0.70757 & 0.70533 & 0.02192 & 0.06172 & 0.14354 & 0.99904 \\
Batch & Race & 0.00527 & 0.08557 & 0.55997 & 0.70612 & 0.02063 & 0.06016 & 0.14196 & 0.99913 \\
 
\bottomrule
\end{tabular}
\end{table*}

\begin{table*}[t]
\centering
\caption{Held-out pair TV by dataset. Lower is better. F and B denote fixed and batch calibration. The gain is B independent minus B race. Split SD is the sample standard deviation of the three draw-averaged gains. Draw SD averages the three within-split standard deviations of paired gains. Wins count positive split means.}
\label{tab:ablation}
\small
\begin{tabular}{lrrrrrrrr}
\toprule
Dataset & F independent & F race & B independent & B race & Gain & Split SD & Draw SD & Wins\\
\midrule
Adult & 0.03995 & 0.03748 & 0.03832 & \textbf{0.03574} & 0.00257 & 0.00074 & 0.00167 & 3/3 \\
Bank Marketing & 0.06030 & 0.05886 & 0.05824 & \textbf{0.05730} & 0.00094 & 0.00055 & 0.00121 & 3/3 \\
California Housing & 0.08069 & 0.07876 & 0.07646 & \textbf{0.07507} & 0.00139 & 0.00107 & 0.00202 & 3/3 \\
Credit Card Fraud & 0.07034 & 0.06866 & 0.06484 & \textbf{0.06318} & 0.00167 & 0.00041 & 0.00030 & 3/3 \\
MAGIC Gamma & 0.07657 & 0.07444 & 0.07382 & \textbf{0.07203} & 0.00178 & 0.00008 & 0.00152 & 3/3 \\
Online Shoppers & 0.06317 & 0.06348 & 0.05865 & \textbf{0.05766} & 0.00099 & 0.00051 & 0.00196 & 3/3 \\
 
\bottomrule
\end{tabular}
\end{table*}

\paragraph{Released tables.}
On split 17 we add Heart Disease, a small-sample stress test. We compare both batch variants with a Gaussian rank copula, conditional trees and saved samples from CTGAN, TabSyn and TabularARGN. We score 5,000 rows per method on the same holdout. Three tree outputs are archived and four were regenerated using the original runner. A sensitivity check uses five generation seeds for each raking variant and five subsamples of each saved export. This varies the released rows while holding the neural fits fixed. Appendix~\ref{app:protocol} gives the protocol.

\paragraph{Additional controls.}
On the same six datasets, splits and draw seeds we test a full-data static fit, a dependence tree, two alternative couplings, and changes to block order, block width and proposal count. These post-hoc runs use the original holdouts. Appendix~\ref{app:bound} gives the algorithms.

\section{Results}
\paragraph{How much does each decision contribute?}
With independent draws, recalibration reduces soft edge TV from 0.03168 to 0.00569, but sampled edge TV only falls from 0.09968 to 0.09202 (Table~\ref{tab:mechanism}). Coupling the draws brings sampled edge TV to 0.08557. Relative to independent sampling on the very same race prefixes, observed normalized squared error is 0.560 versus an analytic expectation of 0.706, a 20.7\% reduction. For the independent batch control, observed and predicted risks agree closely (0.708 versus 0.705).

Held-out pair TV falls from 0.06517 to 0.06172 with batch calibration, then to 0.06016 with coupled sampling. The combined reduction is 7.7\%, of which the draw step accounts for about 31\% in that order. Reversing the order yields almost the same average increments. The fixed race scores 0.06361. The combined reduction ranges from 0.00300 on Bank Marketing to 0.00717 on Fraud.

The race improves batch-calibrated pair TV on 46 of 54 matched draws and on all 18 draw-averaged splits (Table~\ref{tab:ablation}). All six datasets also improve on mean three-way TV. The combination beats fixed independent sampling in all 54 paired comparisons on both pair and three-way TV. Splits reuse records and draws reuse fits. The 54 comparisons are dependent. Omitting one dataset at a time gives mean coupling gains between 0.00135 and 0.00168. This sensitivity check describes the six benchmarks and is not a population confidence interval.

\begin{table*}[t]
\centering
\caption{Additional controls at 5,000 rows, averaged as in Table~\ref{tab:mechanism}. Sampled TV and risk concern fitted edges, which differ for Chow--Liu and are omitted there. The last column counts splits on which the default Race 32 has lower mean held-out pair TV than the indicated method. The independent and Race 32 rows repeat the batch conditions for comparison.}
\label{tab:alternatives}
\small
\begin{tabular}{lrrrrrr}
\toprule
Method & Sampled TV & Risk & TV$_1$ & TV$_2$ & TV$_3$ & Race 32 wins\\
\midrule
Chow--Liu & --- & --- & 0.01920 & 0.07534 & 0.16972 & 18/18 \\
Full fixed & 0.09553 & 0.79219 & 0.02241 & 0.06293 & 0.14486 & 18/18 \\
Independent & 0.09202 & 0.70757 & 0.02192 & 0.06172 & 0.14354 & 18/18 \\
Stratified CDF & 0.08547 & 0.54017 & 0.02066 & 0.05997 & 0.14154 & 6/18 \\
Dirichlet & 0.08725 & 0.59339 & 0.02104 & 0.06060 & 0.14240 & 15/18 \\
Random blocks & 0.09087 & 0.66159 & 0.02064 & 0.06057 & 0.14258 & 14/18 \\
Race 8 & 0.08672 & 0.58056 & 0.02104 & 0.06058 & 0.14223 & 13/18 \\
Race 128 & 0.08699 & 0.58545 & 0.02067 & 0.06032 & 0.14217 & 10/18 \\
Race 32 & 0.08557 & 0.55997 & 0.02063 & 0.06016 & 0.14196 & --- \\
 
\bottomrule
\end{tabular}
\end{table*}

\paragraph{What does the bound predict?}
For each of the 18 splits we replay draw 17 with batch calibration and compute Equation~\eqref{eq:single} before each multi-parent draw. On these prefixes the independent risk averages 0.7090. The lower bound on the gain averages 0.1213, giving a conditional risk ceiling of 0.5877, a guaranteed reduction of 17.1\% in the average of the local expectations. The realized average is 0.5595 (Table~\ref{tab:bounds}). These calculations use no holdout data. They bound the cost of drawing each column on the observed path, without predicting which prefixes a different sampler would reach.

\paragraph{Can a stronger static fit close the gap?}
The fixed comparator may suffer from estimating its correction factors on only 5,000 rows. In a post-hoc control we use every fitting row for that step. Pair TV improves from 0.06517 to 0.06293, closing about two thirds of the gap to batch calibration with independent draws (0.06172). A Chow--Liu tree \citep{chow1968} estimated on the same outcome codes yields 0.07534 despite the best one-way TV in Table~\ref{tab:alternatives}. Matching individual column distributions leaves substantial room to improve pair counts.

\paragraph{Which coupling should one use?}
The strongest alternative in mean pair TV is also the simplest. Stratifying a single uniform per row within the same sorted blocks yields 0.05997. It beats Race on four of six dataset means and 12 of 18 split means. How often does the failure in Section~\ref{sec:race} matter here? On the same 18 paths used for the bound, we compute exact conditional CDF variances for individual parent--child cells (Appendix~\ref{app:bound}). Among 1,051,691 cell instances with independent variance at least one, only one has a variance increase above 1\%. The worst increase is 1.03\%. These cells exclude arbitrary subgroups and unions of outcomes. For this workload, stratified CDF is a strong practical choice. Race offers a guarantee against independent sampling for every fixed encoded cell and is invariant in law to relabeling the current outcomes at fixed blocks.

Using a Dirichlet copula for the race gives 0.06060. Permuting rows before forming blocks raises sampled edge TV from 0.08557 to 0.09087, close to independent sampling (0.09202). The difference is smaller on held-out pairs. Sorted blocks of 8 and 128 both improve on independence. No block size wins on every dataset (Table~\ref{tab:bydataset}).

\begin{figure}[t]
\centering
\begin{tikzpicture}
\begin{axis}[
 width=0.98\columnwidth,height=5.4cm,
 xmin=-0.12,xmax=2.12,xtick={0,1,2},xticklabels={{1,024},{5,000},{20,000}},
 ymin=0,ymax=5.6,ytick={0,1,2,3,4,5}, ymajorgrids,grid style={black!12},
 xlabel={Rows in one proposal batch},ylabel={Pair TV reduction ($\times 10^{-3}$)},
 tick label style={font=\footnotesize},label style={font=\small},
 axis line style={black!55}]
\pgfplotsinvokeforeach{adult,bank_marketing,california_housing,creditcard_fraud,magic_gamma,online_shoppers}{
 \addplot[black!37,mark=*,mark size=1pt] table[x expr=\coordindex,y expr=1000*\thisrow{#1}]{figures/sizes.dat};
}
\addplot[blue!65!black,very thick,mark=*] table[x expr=\coordindex,y expr=1000*\thisrow{mean}]{figures/sizes.dat};
\end{axis}
\end{tikzpicture}
\caption{Independent minus Race pair TV under batch calibration. Each thin line averages nine draws on one dataset. The thick line is the equally weighted mean.}
\label{fig:sizes}
\end{figure}
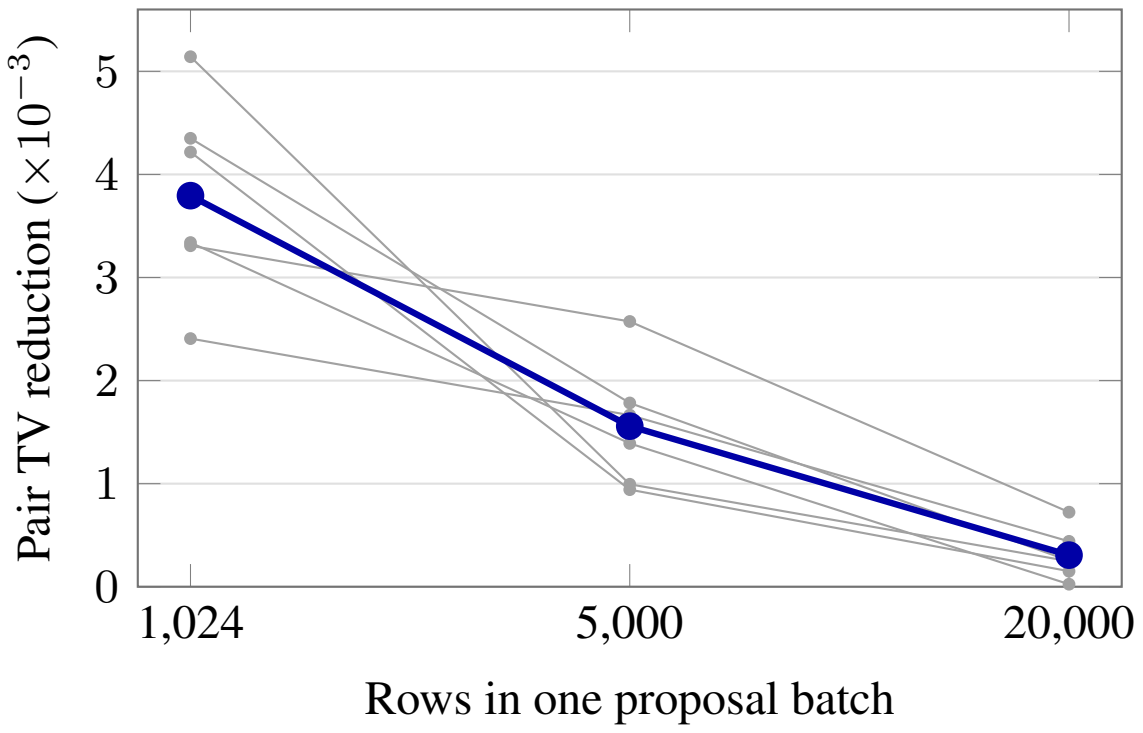

\paragraph{How does batch size matter?}
Repeating the batch comparison at 1,024 and 20,000 rows gives a mean pair TV reduction of 0.00379 and 0.00031, respectively, against 0.00156 at 5,000 (Figure~\ref{fig:sizes}). The gain shrinks on every dataset. As the release grows, randomness in the synthetic counts accounts for less of the discrepancy with a fixed finite holdout.

\begin{table*}[t]
\centering
\caption{Released tables evaluated by held-out pair TV on the seed-17 split, 5,000 rows per method. Independent and Race both use batch calibration. ARGN denotes TabularARGN. Bold marks the minimum before rounding. The mean weights each dataset equally.}
\label{tab:matched}
\begin{tabular}{lrrrrrrr}
\toprule
\methods\\
\midrule
Adult & \textbf{0.0378} & 0.0383 & 0.0811 & 0.2341 & 0.0568 & 0.0486 & 0.0469 \\
Bank Marketing & 0.0601 & \textbf{0.0581} & 0.0779 & 0.1734 & 0.0734 & 0.0672 & 0.0628 \\
California Housing & \textbf{0.0762} & 0.0777 & 0.1374 & 0.2255 & 0.0876 & 0.1035 & 0.0938 \\
Credit Card Fraud & 0.0641 & 0.0634 & 0.0977 & 0.2359 & \textbf{0.0615} & 0.0835 & 0.0736 \\
Heart Disease & 0.2363 & \textbf{0.2347} & 0.2420 & 0.3335 & 0.2506 & 0.2575 & 0.2401 \\
MAGIC Gamma & \textbf{0.0710} & 0.0731 & 0.1704 & 0.2204 & 0.0747 & 0.0950 & 0.0792 \\
Online Shoppers & 0.0575 & \textbf{0.0556} & 0.0779 & 0.2920 & 0.0693 & 0.0787 & 0.2256 \\
\midrule Mean & 0.0862 & \textbf{0.0858} & 0.1263 & 0.2450 & 0.0963 & 0.1049 & 0.1174 \\
 
\bottomrule
\end{tabular}
\end{table*}

\paragraph{Do the gains survive release?}
After screening, Race reduces five-draw mean pair TV relative to Independent on all seven tables, from 0.08646 to 0.08517 overall. On the single seed-17 draw Race wins four of seven. It also has lower pair TV than the copula and conditional trees on all seven tables.

\paragraph{How well does Tab Raking compete with neural generators?}
On split 17, mean pair TV is 0.08583 for Race, 0.09627 for TabSyn, 0.10487 for TabularARGN and 0.24497 for CTGAN (Table~\ref{tab:matched}). Race has lower error on six, seven and seven datasets, respectively. The same dataset rankings hold for the five-draw means, although the ranges for Race and TabSyn overlap on MAGIC Gamma. Excluding Heart Disease, whose holdout has only 45 rows, leaves the ranking of the means unchanged (0.0610, 0.0705, 0.0794 and 0.2302).

\begin{figure}[t]
\centering
\begin{tikzpicture}
\begin{axis}[
 width=0.93\columnwidth,height=5.5cm,
 xmin=0,xmax=0.041,ymin=-0.55,ymax=5.55,y dir=reverse,
 ytick={0,1,2,3,4,5},yticklabels={Adult,Bank,Housing,Fraud,MAGIC,Shoppers},
 xlabel={Pair TV minus real-subsample TV},
 scaled x ticks=false,xtick={0,0.01,0.02,0.03,0.04},xticklabels={0,0.01,0.02,0.03,0.04},
 tick label style={font=\footnotesize},label style={font=\small},
 xmajorgrids,grid style={black!14},axis line style={black!55},
 legend style={at={(0.5,1.02)},anchor=south,legend columns=3,draw=none,font=\footnotesize}]
\addplot[only marks,blue!65!black,mark=*]
 table[x=balanced,y expr=\coordindex]{figures/excess.dat};
\addlegendentry{Race}
\addplot[only marks,orange!80!black,mark=square*]
 table[x=tabsyn,y expr=\coordindex]{figures/excess.dat};
\addlegendentry{TabSyn}
\addplot[only marks,black!65,mark=triangle*]
 table[x=tabularargn,y expr=\coordindex]{figures/excess.dat};
\addlegendentry{ARGN}
\end{axis}
\end{tikzpicture}
\caption{Excess pair TV relative to a 5,000-row sample of real fitting records, evaluated on the same holdout. Heart Disease has only 212 fitting records and is ineligible.}
\label{fig:excess}
\end{figure}
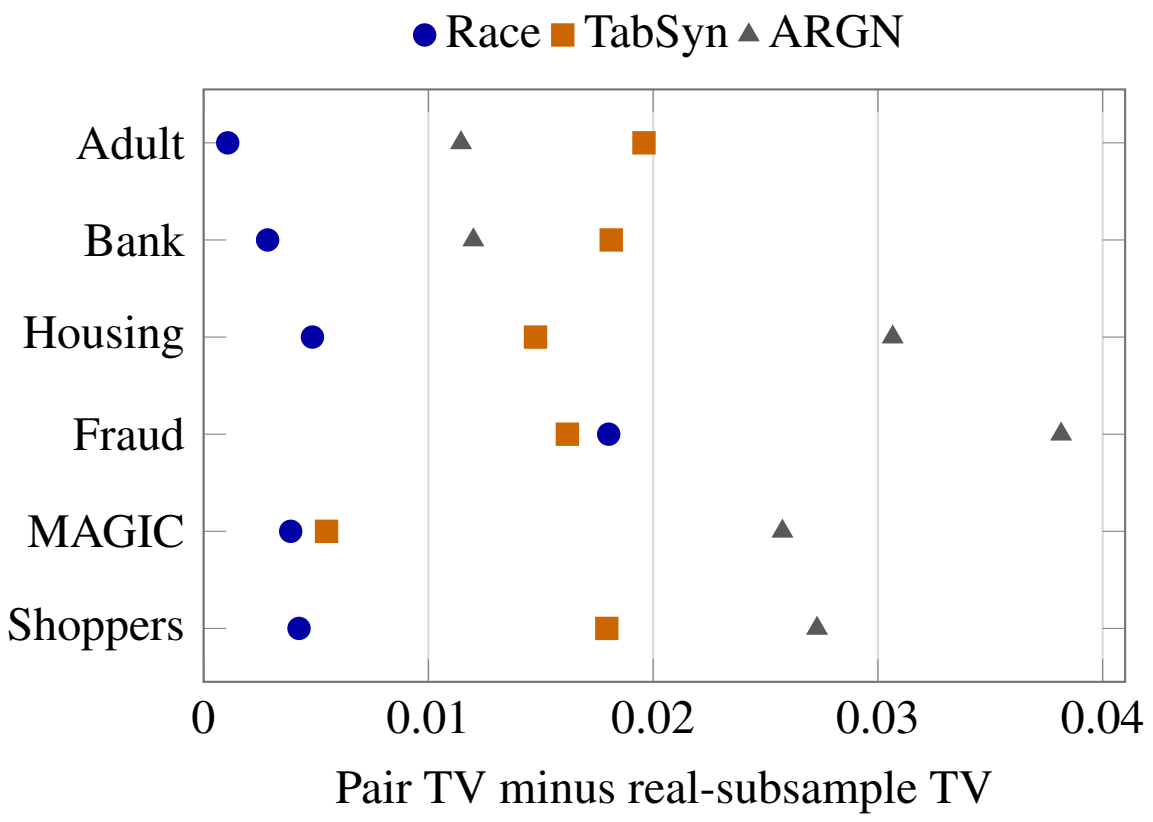

\paragraph{How large are the differences?}
Two real samples also disagree. On the six datasets with at least 5,000 fitting records, a size-matched subsample of those records has mean TV 0.0552 against the holdout, compared with 0.0610 for Race. The gap is below 0.005 on five of the six tables (Figure~\ref{fig:excess}). This reference can be beaten by reducing count variance on a particular workload.

\begin{table}[t]
\centering
\caption{Post-hoc resolution check. Mean pair TV on all seven releases, using all pairs or only pairs absent from the fitted graph. Bins denotes the requested number of numeric quantile bins. Ties can reduce it.}
\label{tab:resolution}
\small
\setlength{\tabcolsep}{3pt}
\begin{tabular}{rrrrrrr}
\toprule
 & \multicolumn{3}{c}{All pairs} & \multicolumn{3}{c}{Nonedges}\\
\cmidrule(lr){2-4}\cmidrule(lr){5-7}
Bins & Race & TabSyn & ARGN & Race & TabSyn & ARGN\\
\midrule
4 & 0.0575 & 0.0665 & 0.0775 & 0.0601 & 0.0654 & 0.0717 \\
8 & 0.0858 & 0.0963 & 0.1049 & 0.0897 & 0.0962 & 0.1003 \\
16 & 0.1294 & 0.1400 & 0.1462 & 0.1332 & 0.1400 & 0.1418 \\
32 & 0.1968 & 0.2047 & 0.2097 & 0.2011 & 0.2061 & 0.2067 \\
 
\bottomrule
\end{tabular}
\end{table}

\paragraph{Is the advantage confined to fitted pairs?}
As a post-hoc check, we freeze all releases and vary the number of evaluation bins. We also remove every pair used as a parent--child edge and evaluate all three methods on the same remaining pairs. These pairs were available for parent selection but never supplied a direct calibration target. At eight bins, mean nonedge TV is 0.0897 for Race versus 0.0962 for TabSyn and 0.1003 for TabularARGN. Race improves on TabSyn on five datasets and on TabularARGN on seven. The advantage in the mean persists at all four resolutions (Table~\ref{tab:resolution}). This check separates the result from simply reproducing the fitted histograms. It does not isolate the contribution of indirect dependencies from that of accurate one-way margins.

\paragraph{What else is preserved?}
Race has lower one-way TV than TabSyn and TabularARGN on all seven datasets, and lower three-way TV on five and six, respectively. Predictive transfer is mixed. On Adult, a classifier trained on Race reaches 0.7875 balanced accuracy versus 0.7476 for TabSyn. On California Housing, Race improves pair TV over TabSyn (0.0777 versus 0.0876) but yields higher prediction RMSE (67,288 versus 55,506).

\paragraph{What the query metric does not measure.}
Credit Card Fraud illustrates a distinction between small absolute errors and reliable conditioning on rare events. The race release has nine positives, close to the fitting prevalence, and pair TV 0.0634 versus 0.0615 for TabSyn. Yet a boosted detector distinguishes it with AUC 0.951, versus 0.562 for TabSyn. A classifier trained on either synthetic table achieves average precision near 0.002. For a class of probability $p$, even replacing its entire conditional distribution changes joint TV by at most $p$ when everything else stays fixed. Thus class-conditional use calls for an explicit conditional evaluation.

\section{Discussion}
\paragraph{How much model complexity is necessary?}
For these low-order queries, a simple statistical generator competes with modern neural generators. Even with independent multi-parent draws, mean pair TV is 0.08616, already below all three neural means. Thus most of the observed gap precedes coupling. The fitted tables directly describe many of the events being counted. Recalibrating on the generated rows targets errors in those counts directly. These comparisons concern specific configurations and do not isolate a causal effect of model capacity.

\paragraph{Why is generation fast?}
Fitting selects parents and tabulates empirical frequencies. It requires no neural network training or gradient updates. The six calibration sweeps operate on the current proposal batch. On CPU, parent selection, fitting, generation and screening together took 0.11--1.63 seconds for 5,000 released rows (Table~\ref{tab:costs}), excluding file loading and evaluation. In the factorial study, coupling raised mean instrumented sampling time from 0.136 to 0.181 seconds.

\paragraph{Limitations.}
Low pair error can coexist with missing higher-order signal (Appendix~\ref{app:parity}). Coupled rows are dependent, which matters for statistical inference. Fitting budgets and postprocessing differ across methods. Each neural result comes from one saved fit. Direct comparison with DISCO remains open.

\section{Conclusion}
For low-order counts, recalibrating a statistical model on the generated rows and coordinating the draws both improve accuracy. For each fixed encoded cell, the race guarantees expected convex loss no greater than that of independent sampling. The practical choice of generator still depends on the queries and predictive tasks a release must support.

\label{end:body}
\section*{Impact Statement}
Accurate aggregate queries can support software testing and exploratory analysis. Small aggregate errors can coexist with biased subgroup estimates, and a synthetic release can disclose information about individuals. Excluding exact fitting rows is not differential privacy. Release decisions require a separate privacy assessment and appropriate permissions.

\section*{AI Disclosure Statement}
OpenAI Codex assisted with the literature search, code, analysis of existing results, figure preparation and drafting of the manuscript. The benchmark generators
and scoring procedures operate without a language model. The authors are responsible for the mathematics, experiments and citations.

\bibliography{references}
\bibliographystyle{icml2027}
\clearpage
\appendix
\onecolumn
\section{Reproduction protocol}
\label{app:protocol}
\paragraph{Data.}
We use the 32,561-row training-file variant of \href{https://archive.ics.uci.edu/dataset/2/adult}{Adult},
the 11,162-row redistributed \href{https://archive.ics.uci.edu/dataset/222/bank+marketing}{Bank Marketing} table,
the 20,640-row \href{https://www.dcc.fc.up.pt/~ltorgo/Regression/cal_housing.html}{California Housing} variant with ocean proximity,
the 284,807-row \href{https://www.kaggle.com/datasets/mlg-ulb/creditcardfraud}{ULB/Worldline credit card fraud} table without transaction time,
the 302 distinct rows of the redistributed Cleveland \href{https://archive.ics.uci.edu/dataset/45/heart+disease}{Heart Disease} file,
the 19,020-row \href{https://archive.ics.uci.edu/dataset/159/magic+gamma+telescope}{MAGIC Gamma} table and
the 12,330-row \href{https://archive.ics.uci.edu/dataset/468/online+shoppers+purchasing+intention+dataset}{Online Shoppers} table.
These links identify source families. Matching the variant and row order matters. The supplement records file hashes for the six factorial datasets. We use the named split seed in NumPy's default generator to permute rows. The first 10\% form the holdout and the next 10\% a reserve, both rounded down. Heart Disease uses 15\% for each. We fit on the remainder. Heart Disease enters only the release comparison. Its 45-row holdout makes estimates especially noisy. The additional partitions use the same source tables as the exploratory ones, not new populations.

\paragraph{Generator.}
Rank eligible parents on the first 20,000 fitting rows or all if fewer. Numeric pairs use absolute Pearson correlation with adjusted squared correlation truncated at zero, categorical pairs use bias-corrected Cram\'er's V, and mixed pairs use a corrected correlation ratio. Required mappings take precedence. The automatic graph has 65, 81, 39, 159, 63, 45 and 87 edges in the dataset order above on split 17. Discrete codes follow first occurrence. Continuous values and counts with more than 512 distinct values use up to 24 quantile bins per sign, with zero and missingness as separate atoms. Counts with 11--512 distinct values keep their outcomes but use pooled decile groups as parents. Dates and other discrete outcomes retain their observed levels. Decoding interpolates empirical order statistics within continuous bins and samples observed integers within pooled count bins. Declared precision is applied after decoding.

\paragraph{Fixed factors and paired runs.}
The fixed comparator samples up to 5,000 real fitting rows without replacement, using the split seed and the full training codebook. For each parent and level it stores the elementwise product of the six clipped correction vectors. Multiplying these factors into the seed and normalizing once gives the same row probabilities as replaying the saved updates, since intermediate normalizers are row scalars. A level absent on the calibration prefix receives no relative preference from its constant correction. The frozen comparator isolates when the factors are estimated. Table~\ref{tab:alternatives} also tests a full-data version. Each generation seed initializes a fresh random stream. Matched seeds do not imply identical random numbers after the two draw algorithms diverge.

\paragraph{Diagnostics.}
For each multi-parent edge, soft and sampled error compare $E_a/n$ and $\widetilde T_a/n$ respectively to $T_a/n$. Risk is $\|\widetilde T_a-T_a\|_F^2/n$. We average edges within a run, then draws within split, splits within dataset and datasets equally. The independent risk in Table~\ref{tab:mechanism} uses Equation~\eqref{eq:risk} on the actual probability matrix at each step, including in the coupled runs. The observed difference estimates a sampling effect without using a different prefix for the counterfactual. The comparison of entire generated tables, in contrast, includes propagated differences in later prefixes. The first split and draw for both batch variants are checked row for row against the production implementation.

\paragraph{Release and baselines.}
Tab Raking screens decoded proposals against declared hard rules and exact matches to fitting rows. It draws another batch when needed, retains the first eligible rows up to the requested count and shuffles the release. The Gaussian rank copula uses empirical inverse transforms, lexical categorical ordering and Ledoit--Wolf shrinkage. Saved neural samples retain their native postprocessing. We take a uniform sample of 5,000 rows without replacement with random state 17 from each larger export. There is no selection among draws. Fit counts, split index hashes and sample hashes are recorded. When both sources are available we compare modeled fitting and test frames. For each of the 21 neural exports we verified the sample hash against the scoring record and checked the dataset, seed and input size in the manifest. The manifests record seed 17, 300 CTGAN epochs (100 for Fraud and 2,000 for Heart), 50 TabSyn sampling steps, and the Medium TabularARGN configuration with at most 100 epochs and value protection disabled. All three export 20,000 rows per dataset or 50,000 for Fraud. For Online Shoppers we use the completed TabularARGN SDK export matching the recorded generator and seed. A separate evaluation report used a different sample and is excluded. The split comparison concerns the rows supplied to each pipeline. The TabSyn preparation recipe allows an internal validation split of about 10\% of the fitting rows. CTGAN and TabSyn use a median fill and a separate missingness indicator for numeric columns with missing values (\texttt{pdays}, \texttt{total\_bedrooms} and \texttt{ca} in their respective datasets). TabularARGN handles missing values internally. The exported files cannot establish every training operation.

The tree generator orders non-target columns by decreasing entropy and the prediction target last. Each step fits 12 depth-five classification trees on 80\% bootstrap samples, with minimum leaf size 20. Numeric targets use up to 16 quantile classes. For each row it chooses a tree uniformly and samples a training value from the reached leaf, followed by native schema repair. Saved outputs existed for Bank Marketing, MAGIC Gamma and Online Shoppers. We reran the original implementation for Adult, California Housing, Credit Card Fraud and Heart Disease on verified fitting rows. A control rerun reproduced the archived MAGIC Gamma CSV byte for byte. These are 20,000-row exports, or 50,000 for Fraud, before subsampling.

\paragraph{Query evaluation.}
All histogram cut points and retained categories come from fitting data. Duplicate quantiles are removed. Discrete values are ranked by decreasing count, breaking ties by label. Values outside the first 12 levels are pooled. Missingness has its own code. We average TV across all single columns and all unordered pairs. For triples we use all combinations up to 128, otherwise a uniform sample of 128 without replacement (seed 2027). The nonedge analysis removes every unordered direct edge, including required parents, from every method's evaluation. Between 6 and 276 nonedges remain per table. Sparse histograms have a nonzero real-versus-real sampling discrepancy. The matched files include a 5,000-row fitting subsample where feasible for scale.

\paragraph{Other metrics.}
Association evaluation uses up to 20,000 rows per side, absolute Pearson correlation, corrected Cram\'er's V and the unadjusted correlation ratio. For pairs with real association $a>0.2$ we average $\min(1,\widehat a/a)$. This capped score does not penalize overestimation. The detector uses equal sample sizes of at most 2,000 per class and five stratified folds. We report pooled out-of-fold ROC AUC for a histogram gradient booster with 200 iterations and up to 31 leaves. The utility model uses 125 boosting iterations, up to 15 leaves and a minimum of 5 observations per leaf. Preprocessing fits on each learner's training data with median imputation, missingness indicators, numeric scaling and categorical one-hot encoding. Utility always tests on the full real holdout. The real-fit reference uses all fitting rows rather than a size-matched subsample.

\section{Variance calculations and additional comparisons}
\label{app:bound}
\paragraph{Equal binary probabilities.}
We derive Equation~\eqref{eq:block}. To see this, condition on the two stratum labels $u,v$ of one row. Its centered win indicator has conditional mean $h_{uv}=\tfrac12\operatorname{sign}(u-v)$, since equal labels leave the winner to the jitters. For two distinct rows the labels in each coordinate are drawn without replacement. Their covariance is therefore
\[
 \frac{\sum_{u,v}h_{uv}^2-\sum_u(\sum_v h_{uv})^2
                         -\sum_v(\sum_u h_{uv})^2}
      {b^2(b-1)^2}.
\]
Indeed, expand $(\sum_{u,v}h_{uv})^2=0$, exclude equal first or second labels, and add back their intersection. The three sums are $b(b-1)/4$, $b(b^2-1)/12$ and $b(b^2-1)/12$, respectively. Adding the resulting covariance over ordered row pairs gives Equation~\eqref{eq:block}.

\begin{table}[!ht]
\centering
\caption{Conditional squared count risk on the prefixes encountered with draw seed 17 on splits 301--303. The gain bound uses just the clock corresponding to each cell. The upper bound applies to conditional expected risk. A realized draw can exceed it.}
\label{tab:bounds}
\begin{tabular}{lrrrr}
\toprule
Dataset & Independent risk & Gain lower bound & Race upper bound & Observed Race\\
\midrule
Adult & 0.4266 & 0.1140 & 0.3125 & 0.2809 \\
Bank Marketing & 0.6953 & 0.1441 & 0.5512 & 0.5023 \\
California Housing & 0.7595 & 0.1074 & 0.6521 & 0.6348 \\
Credit Card Fraud & 0.9471 & 0.0945 & 0.8526 & 0.8499 \\
MAGIC Gamma & 0.8795 & 0.1356 & 0.7439 & 0.7264 \\
Online Shoppers & 0.5459 & 0.1323 & 0.4135 & 0.3628 \\
Mean & 0.7090 & 0.1213 & 0.5877 & 0.5595 \\
 
\bottomrule
\end{tabular}
\end{table}

\begin{table}[!ht]
\centering
\caption{Additional controls, mean held-out pair TV over nine proposals per method and dataset. Full freezes calibration on all fitting rows. Dir.\ uses the Dirichlet copula. Random permutes rows before blocking. R8, R128 and R32 use sorted blocks of the indicated size.}
\label{tab:bydataset}
\small
\setlength{\tabcolsep}{3pt}
\begin{tabular}{lrrrrrrrrr}
\toprule
Dataset & Chow--Liu & Full & Indep. & CDF & Dir. & Random & R8 & R128 & R32\\
\midrule
Adult & 0.05088 & 0.03932 & 0.03832 & \textbf{0.03542} & 0.03677 & 0.03639 & 0.03662 & 0.03575 & 0.03574 \\
Bank Marketing & 0.06893 & 0.05894 & 0.05824 & \textbf{0.05684} & 0.05795 & 0.05812 & 0.05803 & 0.05841 & 0.05730 \\
California Housing & 0.09394 & 0.07827 & 0.07646 & \textbf{0.07383} & 0.07490 & 0.07428 & 0.07523 & 0.07467 & 0.07507 \\
Credit Card Fraud & 0.07936 & 0.06684 & 0.06484 & 0.06421 & 0.06411 & 0.06385 & 0.06418 & 0.06338 & \textbf{0.06318} \\
MAGIC Gamma & 0.09104 & 0.07487 & 0.07382 & 0.07226 & 0.07214 & 0.07297 & 0.07212 & 0.07222 & \textbf{0.07203} \\
Online Shoppers & 0.06787 & 0.05935 & 0.05865 & \textbf{0.05725} & 0.05772 & 0.05780 & 0.05732 & 0.05753 & 0.05766 \\
 
\bottomrule
\end{tabular}
\end{table}

\paragraph{Exact inverse-CDF comparison.}
For row $i$ let $I_{ik}$ denote the inverse-CDF interval of outcome $k$, and let $J_r=[r/b,(r+1)/b)$. Define $z_{ik}(r)=b\,|I_{ik}\cap J_r|-q_{ik}$, where $|\cdot|$ denotes length. Conditional on the assigned strata, the row jitters are independent. Thus the covariance calculation in Proposition~\ref{prop:gain} becomes an equality with $z$ in place of $h$. The vectors can have opposite order. Summing their inner products over ordered distinct pairs within each block and group, divided by $b(b-1)$, gives the exact gain for the cell. For a union of outcomes, sum their $z$ vectors before taking inner products. The mean counterfactual CDF risk across all cells on the paths in Table~\ref{tab:bounds} is 0.5467. We use all cells for risk, but require independent count variance of at least one when computing relative increases to avoid near-zero denominators. Each split, edge, level and outcome defines a separate cell instance.

\paragraph{Control implementations.}
The Chow--Liu model constructs a maximum spanning tree using empirical mutual information between the outcome codes before any parent pooling. We root the tree at the first column of the automatic order, estimate unsmoothed categorical conditionals, and use the same stratified root and single-parent sampler and decoder as Tab Raking. The full static comparator uses the original parent sets and all fitting rows for the six sweeps, followed by independent multi-parent draws on new rows. The other controls vary only the multi-parent draw. For stratified CDF we assign a random permutation of jittered strata within each sorted block to the rows, using the training code order. For the Dirichlet race we draw independent vectors $D_k\sim\mathrm{Dirichlet}(\mathbf{1}_b)$ across codes and blocks, and replace $U_{ik}$ by $1-(1-D_{ik})^{b-1}$ for $b>1$. This is the marginal CDF transform of a $\mathrm{Beta}(1,b-1)$ variable. Each row still has independent uniforms across codes. The random-block control takes a fresh permutation at each multi-parent column. The size experiment generates one complete proposal batch at each size, bypassing the release wrapper's 5,000-row cap.

\section{Additional results}
\label{app:results}
\paragraph{Earlier controls.}
On exploratory partitions 201--203, with draw seed 17, mean pair TV was 0.13734 with independent columns, 0.08536 with a one-parent cap, 0.06530 with fixed factors and 0.06124 with batch factors. Both multi-parent controls used independent draws. Batch calibration improved on fixed calibration on each of the 18 dataset--split pairs. These runs motivated the factorial study and are not included in its averages.

\begin{table}[!ht]
\centering
\caption{Exploratory holdout pair TV before screening. The first two controls remove some or all graph edges.}
\begin{tabular}{lrrrr}
\toprule Dataset & No parents & One parent & Fixed & Batch\\
\midrule
Adult & 0.0873 & 0.0565 & 0.0411 & 0.0391 \\
Bank Marketing & 0.0878 & 0.0683 & 0.0585 & 0.0566 \\
California Housing & 0.1992 & 0.1012 & 0.0817 & 0.0761 \\
Credit Card Fraud & 0.0993 & 0.0956 & 0.0703 & 0.0646 \\
MAGIC Gamma & 0.2503 & 0.1178 & 0.0776 & 0.0734 \\
Online Shoppers & 0.1002 & 0.0728 & 0.0625 & 0.0576 \\
 
\bottomrule
\end{tabular}
\end{table}

\begin{table}[!ht]
\centering
\caption{Release pair TV, mean $\pm$ sample SD over five draws or archive subsamples (17, 42, 123, 2026, 31415). The same fitting and evaluation partitions are used throughout. Copula was evaluated only once.}
\label{tab:stability}
\small
\setlength{\tabcolsep}{3pt}
\begin{tabular}{lrrrrrr}
\toprule Dataset & Independent & Race & CTGAN & TabSyn & ARGN & Trees\\
\midrule
Adult & $0.0385\pm0.0017$ & $0.0358\pm0.0018$ & $0.2332\pm0.0011$ & $0.0565\pm0.0016$ & $0.0493\pm0.0009$ & $0.0462\pm0.0012$ \\
Bank Marketing & $0.0589\pm0.0011$ & $0.0581\pm0.0004$ & $0.1737\pm0.0017$ & $0.0721\pm0.0011$ & $0.0673\pm0.0012$ & $0.0639\pm0.0011$ \\
California Housing & $0.0787\pm0.0016$ & $0.0768\pm0.0013$ & $0.2244\pm0.0012$ & $0.0870\pm0.0009$ & $0.1021\pm0.0019$ & $0.0927\pm0.0015$ \\
Credit Card Fraud & $0.0647\pm0.0006$ & $0.0636\pm0.0002$ & $0.2341\pm0.0012$ & $0.0622\pm0.0006$ & $0.0836\pm0.0017$ & $0.0738\pm0.0003$ \\
Heart Disease & $0.2358\pm0.0009$ & $0.2350\pm0.0008$ & $0.3317\pm0.0012$ & $0.2510\pm0.0011$ & $0.2574\pm0.0010$ & $0.2378\pm0.0015$ \\
MAGIC Gamma & $0.0734\pm0.0013$ & $0.0722\pm0.0014$ & $0.2211\pm0.0023$ & $0.0740\pm0.0017$ & $0.0927\pm0.0029$ & $0.0787\pm0.0009$ \\
Online Shoppers & $0.0552\pm0.0015$ & $0.0547\pm0.0013$ & $0.2907\pm0.0012$ & $0.0700\pm0.0015$ & $0.0787\pm0.0006$ & $0.2268\pm0.0010$ \\
 
\bottomrule
\end{tabular}
\end{table}

\begin{table}[!ht]
\centering
\caption{Seed-17 raking runs for 5,000 released rows. Proposals, hard failures and exact fitting matches refer to Race and include unused proposals. Wall times in seconds include selection, fitting, generation and screening, excluding CSV loading and evaluation. Apple Silicon CPU, one numerical thread per job. Jobs could overlap.}
\label{tab:costs}
\begin{tabular}{lrrrrrrr}
\toprule Dataset & Fit & Holdout & Proposals & Hard failures & Matches & Independent (s) & Race (s)\\
\midrule
Adult & 26,049 & 3,256 & 10,000 & 1 & 0 & 0.47 & 0.73 \\
Bank Marketing & 8,930 & 1,116 & 10,000 & 39 & 0 & 0.47 & 0.60 \\
California Housing & 16,512 & 2,064 & 5,000 & 0 & 0 & 0.09 & 0.11 \\
Credit Card Fraud & 227,847 & 28,480 & 5,000 & 0 & 0 & 1.64 & 1.63 \\
Heart Disease & 212 & 45 & 10,000 & 0 & 18 & 0.23 & 0.28 \\
MAGIC Gamma & 15,216 & 1,902 & 5,000 & 0 & 0 & 0.12 & 0.15 \\
Online Shoppers & 9,864 & 1,233 & 10,000 & 0 & 44 & 0.48 & 0.57 \\
 
\bottomrule
\end{tabular}
\end{table}

\newcommand{\scoretable}[2]{%
\begin{table}[!ht]
\centering
\caption{#1}
\begin{tabular}{lrrrrrrr}
\toprule\methods\\
\midrule
\input{tables/#2} 
\bottomrule
\end{tabular}
\end{table}}
\scoretable{Held-out one-way TV. Lower is better.}{tv1}
\scoretable{Held-out three-way TV. Lower is better.}{tv3}
\scoretable{Capped retention of strong associations. Higher is better.}{retention}
\scoretable{Boosted real-versus-synthetic ROC AUC. Bold marks the value closest to 0.5.}{boosted}
\scoretable{Fraction of released rows satisfying all local hard rules. Higher is better. A score of one does not imply that every domain invariant was specified.}{validity}

\begin{table}[!ht]
\centering
\caption{Predictive utility on real holdouts. California Housing uses RMSE (lower), Fraud uses average precision (higher), and the remaining datasets use balanced accuracy (higher). Bold compares synthetic methods before rounding.}
\small
\begin{tabular}{lrrrrrrrr}
\toprule\methods & Real fit\\
\midrule
Adult & 0.7743 & \textbf{0.7875} & 0.6240 & 0.6696 & 0.7476 & 0.7678 & 0.7076 & 0.8053 \\
Bank Marketing & 0.8307 & 0.8329 & 0.7831 & 0.7131 & \textbf{0.8443} & 0.8314 & 0.7901 & 0.8704 \\
California Housing & 68,373 & 67,288 & 70,179 & 86,576 & \textbf{55,506} & 64,405 & 72,930 & 49,694 \\
Credit Card Fraud & 0.0203 & 0.0019 & 0.0545 & \textbf{0.6675} & 0.0019 & 0.0019 & 0.0019 & 0.4533 \\
Heart Disease & \textbf{0.9091} & 0.8883 & 0.8646 & 0.8903 & 0.8666 & 0.6601 & 0.8439 & 0.8883 \\
MAGIC Gamma & 0.8006 & 0.8050 & 0.7082 & 0.7314 & \textbf{0.8462} & 0.7860 & 0.7938 & 0.8586 \\
Online Shoppers & 0.7842 & 0.7485 & 0.6896 & \textbf{0.7851} & 0.7530 & 0.6962 & 0.5000 & 0.7837 \\
 
\bottomrule
\end{tabular}
\end{table}

\clearpage
\section{A controlled boundary for pairwise information}
\label{app:parity}
Let $A,B$ be independent fair bits. For $\lambda\in[0,1]$ define $\Pr(Y=A\oplus B\mid A,B)=(1+\lambda)/2$. The four matching cells each have mass $(1+\lambda)/8$ and the four remaining cells each have mass $(1-\lambda)/8$. Every two-way table is uniform. A uniform seed with both parents therefore already satisfies every batch target for $Y$. Changing dependence between rows cannot recover the unobserved within-row parity signal. The distance between the uniform joint law and the truth is $8(\lambda/8)/2=\lambda/2$.

The experiment uses 8,000 fitting rows with exact cell counts and 5,000 draws at each of five seeds. We compare the independent-draw raking control with a multinomial draw from the full eight-cell histogram. At $\lambda=1$ its mean pair TV is 0.0078 while joint TV is 0.5024. Access to the three-way counts reduces joint TV to 0.0135. This isolates an information limitation rather than an optimization failure.

\begin{figure}[!ht]
\centering
\begin{tikzpicture}
\begin{axis}[width=0.72\textwidth,height=6.4cm,
 xlabel={Three-way interaction strength $\lambda$},ylabel={Total variation},
 xmin=0,xmax=1,ymin=0,ymax=0.55,xtick={0,0.25,0.5,0.75,1},
 legend style={at={(0.03,0.97)},anchor=north west,draw=none,font=\small},
 grid=major,grid style={black!12},axis line style={black!65}]
\addplot[blue!65!black,very thick,mark=*]
 table[header=false,x index=0,y index=4]{figures/parity.dat};
\addlegendentry{Raking, joint TV}
\addplot[blue!65!black,thick,dashed,mark=square*]
 table[header=false,x index=0,y index=2]{figures/parity.dat};
\addlegendentry{Raking, mean pair TV}
\addplot[orange!75!black,thick,dotted,mark=triangle*]
 table[header=false,x index=0,y index=3]{figures/parity.dat};
\addlegendentry{Full histogram, joint TV}
\end{axis}
\end{tikzpicture}
\caption{Increasing the parity signal leaves every pair table unchanged. The points show mean empirical errors over five draws.}
\end{figure}
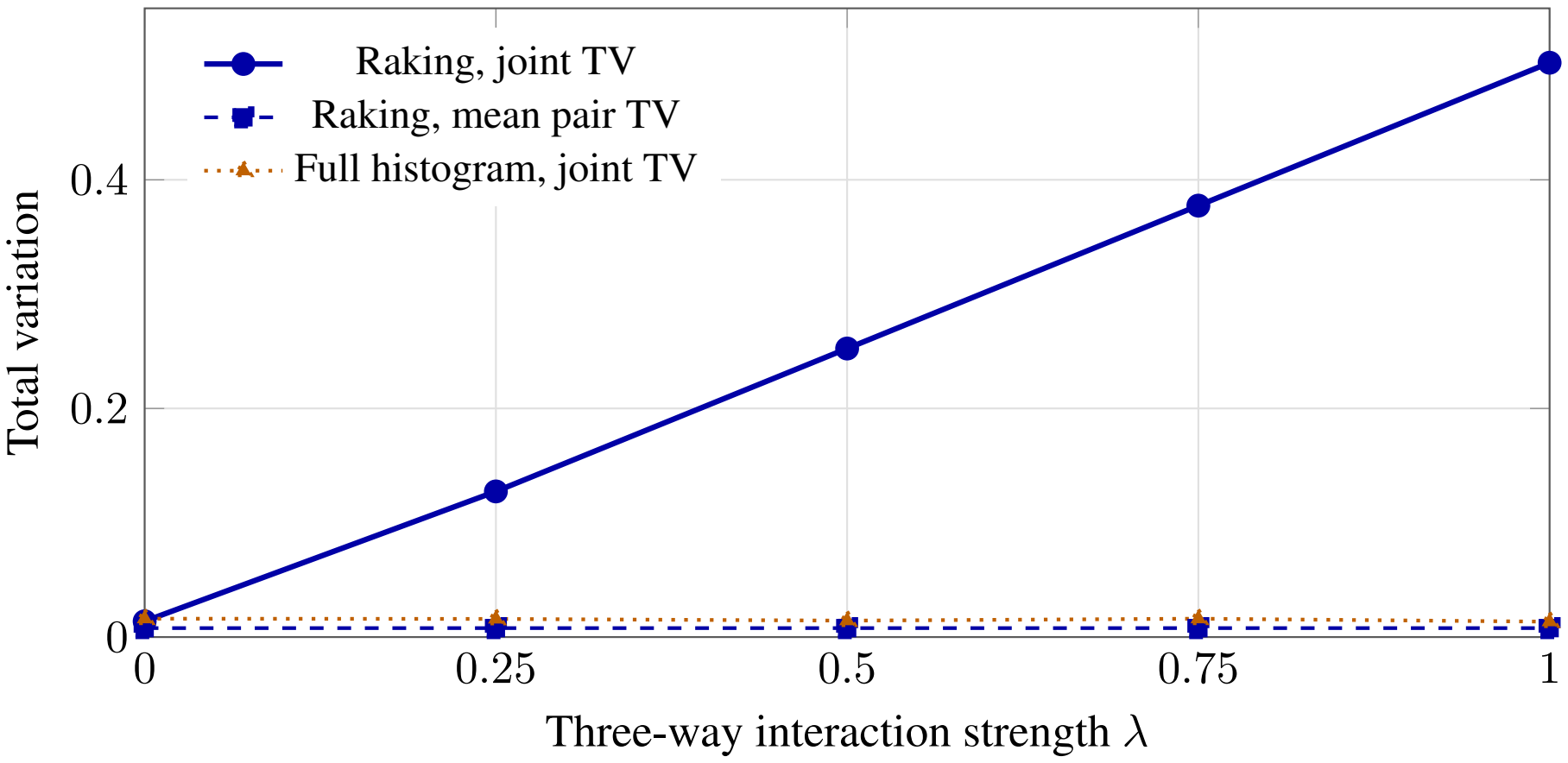

\end{document}